\documentclass[conference,letterpaper,10pt]{IEEEtran}
\usepackage[T1]{fontenc}
\usepackage{amsmath,amssymb,graphicx,booktabs,array,multirow}
\usepackage[table]{xcolor}
\usepackage{tikz,tabularx,capt-of}

\usepackage{cite}
\usepackage[unicode,hidelinks]{hyperref}
\hypersetup{pdftitle={DS-Edit: Attribute Disentanglement and Semantic Steering for Image Editing},pdfauthor={Shuokang Sun and Pengfei Wei}}

\definecolor{head}{HTML}{DCE7F2}
\definecolor{ours}{HTML}{EBF1FA}
\definecolor{focus}{HTML}{FFF7DD}
\definecolor{hit}{HTML}{DDF1D9}
\definecolor{deep}{HTML}{185E85}
\definecolor{good}{HTML}{176B40}
\definecolor{bad}{HTML}{AD3333}
\newcommand{\yes}{\textcolor{good}{$\checkmark$}}
\newcommand{\no}{\textcolor{bad}{$\times$}}
\newcommand{\up}{$\uparrow$}
\newcommand{\dn}{$\downarrow$}
\newcommand{\lead}[1]{\par\noindent\textbf{#1.}\enspace}
\newcommand{\norm}[1]{\lVert #1\rVert_2}
\newcommand{\figcap}[1]{\caption{#1}}
\newcommand{\tbl}[1]{\par\noindent{\footnotesize #1\par}}

\begin{document}
\title{DS-Edit: Attribute Disentanglement and\\Semantic Steering for Image Editing}
\author{\IEEEauthorblockN{Shuokang Sun}
\IEEEauthorblockA{Hainan Tropical Ocean University\\
\href{mailto:242650056@stu.hntou.edu.cn}{\texttt{242650056@stu.hntou.edu.cn}}}
\and
\IEEEauthorblockN{Pengfei Wei}
\IEEEauthorblockA{Sun Yat-sen University\\
\href{mailto:weipf@mail2.sysu.edu.cn}{\texttt{weipf@mail2.sysu.edu.cn}}}}

\maketitle
\begin{figure*}[t]
\centering
\includegraphics[width=\linewidth]{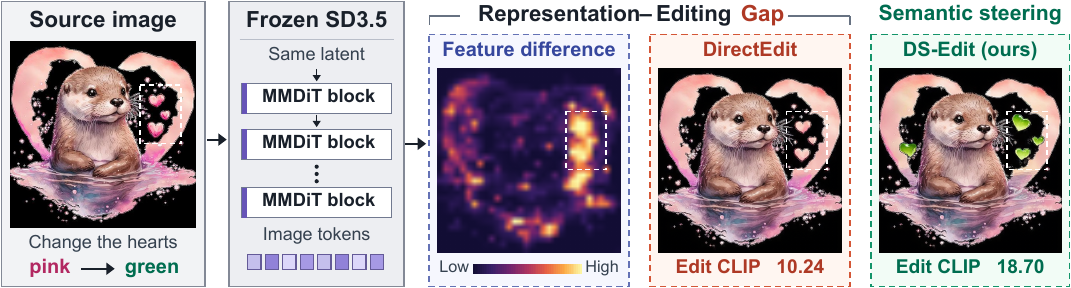}
\caption{\textbf{From local responses to semantic steering.} (a) The instruction asks for the pink hearts beside the otter to turn green. (b) Brighter regions indicate larger feature differences between prompts at the same inversion state. The small heart in the white box elicits a strong response yet remains pink when DirectEdit uses the predicted mask. (c) With the same mask, DS-Edit turns the heart green by combining the local feature shift with a target anchor. Higher Edit CLIP indicates better alignment with the target prompt in the edited region.}
\label{fig:mot}
\end{figure*}
\begin{abstract}
Text-guided image editing often requires changing one attribute of an object while preserving others at the same location. A diffusion model can respond strongly to a prompt change in its intermediate features even when the requested edit is absent from the output. We present DS-Edit, a training-free method that converts these responses into local steering vectors. At a shared inversion state, we use the magnitude of the feature difference between prompts to locate the edit and its direction to guide generation. To disentangle overlapping attribute changes, we reinforce the intended shift with a target anchor estimated across contexts and project the combined update onto the orthogonal complement of an image-specific protection subspace. Spatially adaptive norm recovery then adjusts steering strength while preserving orthogonality. On PIE-Bench, DS-Edit achieves the best structural distance, background LPIPS, MSE, and SSIM among the methods compared. Paired experiments show that steering improves alignment with the target prompt under the same spatial mask.
Project repository: \mbox{\href{https://github.com/B-D-Q-X/DS-Edit}{\textcolor{deep}{\texttt{https://github.com/B-D-Q-X/DS-Edit}}}}.
\end{abstract}
\begin{IEEEkeywords}
Image editing, semantic steering, attribute disentanglement, feature space, diffusion models
\end{IEEEkeywords}

\section{Introduction}
Color can change while shape, texture, and gloss remain intact. Yet these attributes jointly determine the appearance of the same pixels. Selective visual control requires isolating one change within a shared representation.

In text-guided editing, inversion reconstructs the source, while attention control or spatial blending restricts the edit region~\cite{sd3,p2p,null,direct}. Recoloring an object and changing its material, however, can involve identical regions. Even with accurate localization, the model must decide how to update the representation at each location.

Consider the pink hearts beside the otter in Fig.~\ref{fig:mot}(a). Asking for green hearts at a fixed inversion state produces a pronounced feature difference around the small heart on the right. Yet the heart remains pink in the masked output in Fig.~\ref{fig:mot}(b). Can this internal response steer generation directly?

Swapping the prompts reverses the feature difference but preserves its magnitude. Opposite edits can thus yield identical response maps and opposite feature shifts. This observation motivates local semantic steering. Yet the raw shift reflects both the edit and the scene, so amplifying it may alter unrelated attributes.

We introduce \textbf{DS-Edit} (Disentangled Semantic Steering for Image Editing), which separates attribute directions in the feature space of a frozen generator. We estimate a shared target direction from the same semantic change expressed in different contexts. We also identify attributes to preserve in the current image and project the combined update onto the orthogonal complement of their span. Finally, we adjust the update magnitude along the retained direction according to the local response. With the same spatial mask, steering produces the requested green heart in Fig.~\ref{fig:mot}(c).

Our contributions are fourfold.
\begin{itemize}
\item We introduce \textbf{local semantic steering} that turns prompt-induced feature differences into spatially selective updates within a frozen generator.
\item We combine a \textbf{cross-context target anchor} with a \textbf{dynamic protection subspace} to reinforce the intended shift and suppress components aligned with other attributes.
\item We develop \textbf{spatially adaptive norm recovery} to control update strength independently of the direction retained after projection.
\item We quantify the effect of steering on text alignment in \textbf{paired experiments} and verify layer by layer that norm recovery preserves orthogonality.
\end{itemize}

\section{Related Work}
\lead{Inversion-based image editing}
Inversion provides a shared starting point for reconstruction and editing. Prompt-to-Prompt controls cross-attention to maintain spatial correspondence~\cite{p2p}. Null-text Inversion optimizes unconditional embeddings to improve reconstruction~\cite{null}, while Direct Inversion assigns reconstruction and editing to separate branches~\cite{pie}. For flow models, FlowEdit constructs a direct transport path between source and target distributions~\cite{flowedit}. DirectEdit improves inversion accuracy through stepwise correction and preserves source content through branch interactions~\cite{direct}. We exploit the resulting correspondence to measure prompt-induced feature shifts at a shared image state.

\lead{Semantic steering and attribute disentanglement}
SEGA steers diffusion with semantic directions~\cite{sega}, and Self-Guidance uses internal responses to control object position and appearance~\cite{self}. Other approaches study vector fields along generation trajectories~\cite{fields}, visual concepts shared across prompts~\cite{few}, and constrained edit fields~\cite{cef}. We focus on attribute coupling within a steering vector. Inspired by the use of language models for semantic factor discovery in SAGE~\cite{sage}, we combine a multimodal language model with CLIP~\cite{clip} to identify attributes to protect. We estimate both target and protected directions in the generator's own feature space so that we can separate their components at each layer.

\section{From Prompt Responses to Local Steering}

\subsection{Target Alignment Under Spatial Constraints}
With inversion trajectories and sampling settings fixed on PIE-Bench, adding a predicted mask reduces background LPIPS from 67.64 to 18.29. Meanwhile, CLIP similarity in the edited region falls from 22.52 to 21.88. To understand why the requested change can remain weak, we trace the intermediate features around the target object.

\subsection{From Response Magnitude to Edit Direction}
For Fig.~\ref{fig:mot}(b), we compute the root mean square (RMS) of the feature difference across channels at each location. We aggregate responses across timesteps and layers and use the annotated mask to measure mean responses inside and outside the edit region.

The edit region covers 21.18\% of the image. Its mean normalized response is 0.322, about 2.6 times the response outside it (0.125). Combining the local shift with a cross-context anchor turns the small heart green and raises edited-region CLIP from 10.24 to 18.70. The protection basis is empty for this image, so the example isolates the effects of local steering and target anchoring together.

\lead{Design implications}
Magnitude localizes the response, while the signed shift supplies a candidate edit. Steering must separate this shift from changes to other attributes at the same location.
\section{Local Steering with Attribute Disentanglement}
\begin{figure*}[t]
\centering
\includegraphics[width=\linewidth]{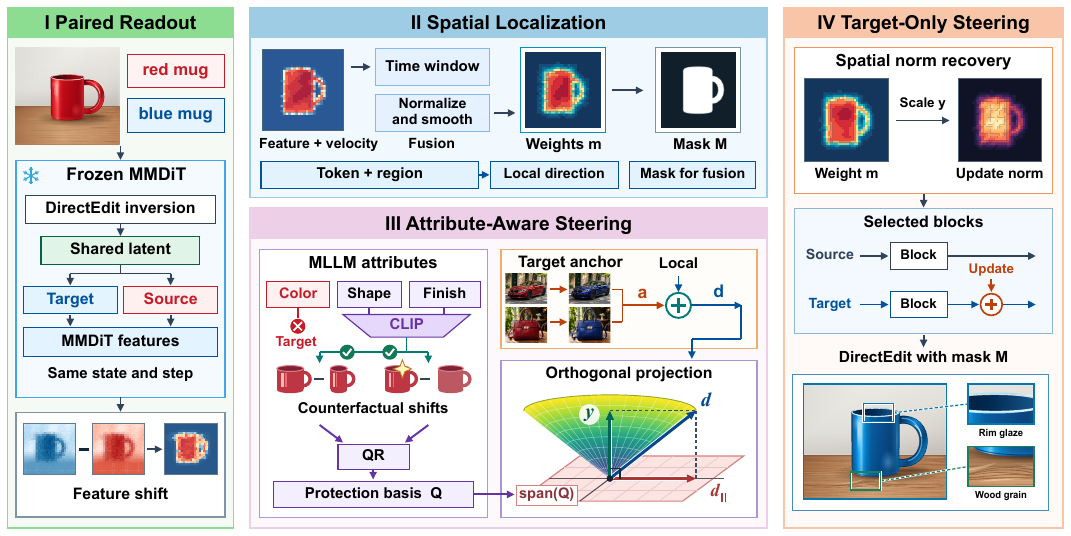}
\input{fig2-caption}
\label{fig:method}
\end{figure*}

Given an image $I$ and prompts $c_{\rm src}$ and $c_{\rm tgt}$, DS-Edit steers a frozen generator at inference time (Fig.~\ref{fig:method}). Paired readout and localization provide a direction at each image location. Attribute projection selects its components, and norm recovery sets its strength. Implementation details appear in Appendix~A.

\subsection{Paired Readout at a Shared Inversion State}
Independent trajectories can introduce spatial misalignment into feature comparisons. We use DirectEdit inversion and stepwise correction~\cite{direct} to compare prompts at the same source inversion state $z_t$ at timestep $t$.

Let $h_i^\ell(z,c)$ be the image feature row vector at location $i$ in layer $\ell$ for state $z$ and prompt $c$, and $v(z,c)$ the predicted velocity field. The feature and velocity shifts are
\begin{equation}
\begin{aligned}
\Delta_{t,i}^\ell &= h_i^\ell(z_t,c_{\rm tgt})-h_i^\ell(z_t,c_{\rm src}),\\
\delta v_t &= v(z_t,c_{\rm tgt})-v(z_t,c_{\rm src}).
\end{aligned}
\label{eq:readout}
\end{equation}
These differences capture prompt responses in intermediate features and at the model output, respectively. We omit layer and time indices for individual updates.

\subsection{Spatial Localization and Local Directions}
To reduce sensitivity to texture, we aggregate feature shift magnitudes across layers and timesteps and fuse them with velocity difference magnitudes. The resulting map $m$ yields a mask $M$ for DirectEdit blending. Continuous weights $m_i\in[0,1]$ preserve variations in response strength within the mask.

To reconcile local detail with a shared edit across the object, we mix each shift with a regional estimate. With $j$ indexing locations and $\alpha$ weighting local detail, the regional shift $\bar\Delta$ and initial direction $b_i$ are
\begin{equation}
\begin{aligned}
\bar\Delta &= \frac{\sum_j m_j\Delta_j}{\max(1,\sum_j m_j)},\\
b_i &= m_i\bigl[\alpha\Delta_i+(1-\alpha)\bar\Delta\bigr].
\end{aligned}
\label{eq:local}
\end{equation}
The factor $m_i$ suppresses both terms at weakly responding locations.

\subsection{Disentangling Attribute Directions}
To separate the intended shift from incidental changes, we vary context while holding the target transformation fixed, then vary individual attributes while holding the object fixed. A shared feature difference operator makes the resulting directions directly comparable.

\lead{Cross-context target anchor}
The car and handbag in Fig.~\ref{fig:method}(III) share a red-to-blue shift. For prompts $(p,q)$, let $\mathcal D_\ell(p,q)$ be the layer-$\ell$ shift from $p$ to $q$ at matched noise states, averaged over time and space. For a set $\mathcal A$ of prompt pairs expressing the edit, we take the unit direction $\operatorname{dir}$ of the aggregate shift
\begin{equation}
a_\ell=\operatorname{dir}\!\left(
\sum_{(p,q)\in\mathcal A}\mathcal D_\ell(p,q)\right).
\label{eq:target}
\end{equation}
Let $\lambda$ control anchor strength, $s$ denote the layer's feature scale, and $g$ be a nondecreasing saturating function. We form the candidate update
\begin{equation}
d_i=b_i+\lambda s\,g(m_i)\,a_\ell .
\label{eq:anchor}
\end{equation}
The anchor $a_\ell$ is shared across positions and timesteps, while $b_i$ adapts to local content at each step.
\begin{table*}[t]
\caption{\textbf{Editing and preservation on PIE-Bench.} Yellow highlights edited-region CLIP. Bold indicates the best value in each column.}
\label{tab:main}
\centering\small\renewcommand{\arraystretch}{1.13}\setlength{\tabcolsep}{3.7pt}
\begin{tabularx}{\linewidth}{X|c|c|r|rrrr|r>{\columncolor{focus}}r}
\hline
\rowcolor{head}\textbf{Method}&\textbf{Venue}&\textbf{Backbone}&\textbf{Struct.}\dn&\textbf{PSNR}\up&\textbf{LPIPS}\dn&\textbf{MSE}\dn&\textbf{SSIM}\up&\textbf{Full CLIP}\up&\textbf{Edit CLIP}\up\\\hline
PnP~\cite{pnpedit}&CVPR'23&U-Net&24.29&22.46&106.06&80.45&79.68&25.41&22.62\\
MasaCtrl~\cite{masactrl}&ICCV'23&U-Net&24.70&22.64&88.79&81.09&80.76&24.38&21.35\\
InfEdit~\cite{infedit}&CVPR'24&U-Net&24.70&26.31&87.94&75.19&81.33&23.67&21.86\\
Null-text + P2P~\cite{null,p2p}&CVPR'23&SD1.x&13.44&27.03&60.67&35.86&84.11&24.75&21.86\\
InstructPix2Pix~\cite{ip2p}&CVPR'23&SD1.5&58.13&20.95&159.20&230.87&76.39&23.61&21.77\\
RF-Edit~\cite{rfedit}&ICML'25&FLUX&25.15&24.33&121.59&56.98&82.84&25.57&22.54\\
FireFlow~\cite{fireflow}&ICML'25&FLUX&27.40&23.11&128.46&70.75&81.30&26.13&22.87\\
FTEdit~\cite{ftedit}&CVPR'25&SD3.5&21.06&23.49&90.25&61.78&86.23&25.21&21.78\\
FlowEdit~\cite{flowedit}&ICCV'25&SD3.5&23.13&23.29&92.81&69.09&85.22&\textbf{26.71}&\textbf{23.59}\\
FlowAlign~\cite{flowalign}&ICLR'26&SD3.5&33.49&24.06&68.91&54.29&86.33&25.64&22.40\\
DNAEdit~\cite{dnaedit}&NeurIPS'25&SD3.5&11.03&27.71&60.51&26.28&90.13&25.20&22.25\\
SplitFlow~\cite{splitflow}&NeurIPS'25&SD3.5&11.68&27.12&52.93&30.61&89.76&26.29&22.89\\
DirectEdit~\cite{direct}&ICML'26&SD3.5&14.65&\textbf{31.82}&31.36&21.64&92.28&25.64&22.67\\\hline
\rowcolor{ours}\textbf{DS-Edit (Ours)}&--&SD3.5&\textbf{6.22}&31.19&\textbf{21.29}&\textbf{13.58}&\textbf{93.18}&25.65&22.21\\\hline
\end{tabularx}
\raggedright\smallskip\tbl{The first four rows follow FTEdit~\cite{ftedit}, SplitFlow follows its original paper~\cite{splitflow}, and the remaining baselines follow DirectEdit~\cite{direct}, all from Table~I of the respective papers. Structural distance and LPIPS are scaled by $10^3$, MSE by $10^4$, and SSIM by $10^2$. We evaluate structure and CLIP on 700 images and background metrics on 556.}
\end{table*}

\lead{Dynamic protection subspace}
When recoloring an umbrella, coat color may still need protection. Given the image and prompts, a multimodal language model (MLLM) excludes the target object--attribute pair from protection and proposes visible values and alternatives for other attributes. CLIP~\cite{clip} scores each value against the image using standalone and scene-conditioned phrases. Both scores and their combination must favor the source value, with a minimum margin for the combined score.

For each verified attribute $k$, let $p_k$ describe the source value and $\mathcal R_k$ contain counterfactual descriptions that differ only in that value. Using the same operator as for the anchor, we estimate the attribute direction
\begin{equation}
w_{\ell k}=\operatorname{dir}\!\left(
\sum_{q\in\mathcal R_k}\mathcal D_\ell(p_k,q)\right).
\label{eq:protect}
\end{equation}
Thin QR factorization of the matrix with columns $w_{\ell k}^{\top}$ gives the orthonormal basis $Q_\ell$. CLIP verifies the attributes, and the generator supplies their directions.

\lead{Orthogonal decomposition}
Both the local shift and the anchor may affect protected attributes. We therefore decompose their sum into a protected component $d_{i,\parallel}$ and orthogonal residual $y_i$ as follows.
\begin{equation}
d_{i,\parallel}=(d_iQ_\ell)Q_\ell^\top,\qquad
y_i=d_i-d_{i,\parallel}.
\label{eq:project}
\end{equation}
The plane in Fig.~\ref{fig:method}(III) represents the column space of $Q_\ell$. The residual satisfies $y_iQ_\ell=0$. For an empty basis, $y_i=d_i$.

\lead{Why project the combined update}
The order of anchoring and projection matters when a target anchor shares a component with a protected direction. Projecting the local shift first and then adding the anchor would restore that component. Applying \eqref{eq:project} to the sum filters both terms through the same image-specific basis. The residual is the closest admissible update to $d_i$ in Euclidean distance. Indeed, for any other update orthogonal to the protected directions, its difference from $d_i$ contains the same discarded component plus an additional displacement within the orthogonal complement.

\subsection{Spatially Adaptive Norm Recovery}
Projection can shorten the update even where the response is strong. We use $m_i$ to interpolate between the original and projected lengths along the retained direction. For $y_i\ne 0$, the update is
\begin{equation}
u_i=\bigl[(1-m_i)\norm{y_i}+m_i\norm{d_i}\bigr]
\frac{y_i}{\norm{y_i}} .
\label{eq:restore}
\end{equation}
Strong responses restore more of the original length. Since $u_i$ scales $y_i$, it preserves $u_iQ_\ell=0$. If $y_i=0$, we set $u_i=0$.

This separation of direction and magnitude is particularly useful near object boundaries. Two neighboring tokens can lie inside the same blending mask but respond differently to the prompt. Equation~\eqref{eq:restore} restores a larger fraction of the lost length at the more responsive token. At either location, the recovered vector remains parallel to the residual. Rescaling the original candidate instead would amplify the protected component along with the intended change.

We add $u_i$ only to target features at the corresponding layer and step. DirectEdit uses $M$ to blend the steered target with the unchanged source branch.

\section{Experiments}

\subsection{Evaluation Protocol}
\lead{Data and metrics}
We evaluate structural distance and CLIP similarity for the whole image and edited region on all 700 PIE-Bench images~\cite{pie}. We compute background PSNR, LPIPS~\cite{lpips}, MSE, and SSIM on the 556 images with unedited regions. Edited-region CLIP measures local alignment with the target prompt. Background metrics measure changes outside the edit region. We use predicted masks for generation and annotated masks for evaluation.

\lead{Implementation}
All paired runs use frozen SD3.5 Medium with identical inversion trajectories and sampling settings. A multimodal assistant proposes attributes for each image using a fixed prompt. All configurations share the same attribute records and precomputed anchor prompt pairs. Appendices~A--G provide implementation details, extended results and failure cases.

\subsection{Comparison with Existing Methods}
Table~\ref{tab:main} compares DS-Edit with 13 methods on PIE-Bench. DS-Edit achieves the best structural distance and background LPIPS, MSE, and SSIM. Compared with DirectEdit on SD3.5 Medium, structural distance drops from 14.65 to 6.22 and background LPIPS from 31.36 to 21.29, while edited-region CLIP decreases from 22.67 to 22.21. FlowEdit achieves the highest edited-region CLIP of 23.59 with a background LPIPS of 92.81.

\begin{figure*}[t]
\centering
\includegraphics[width=\linewidth]{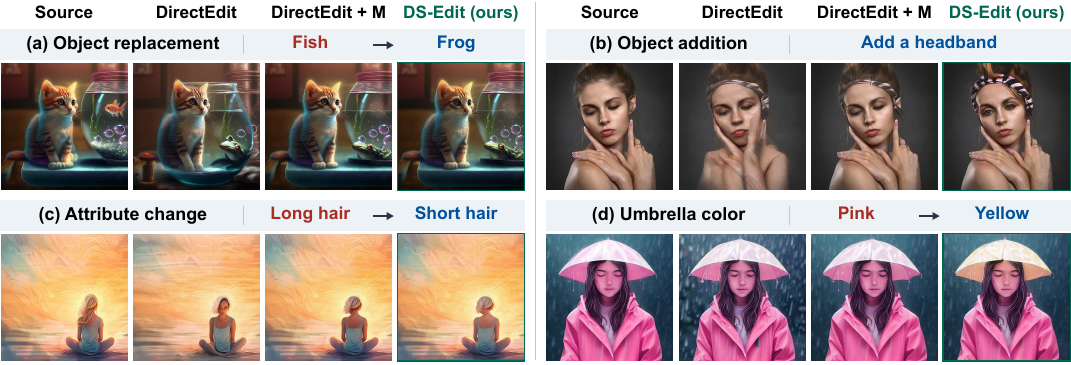}
\figcap{\textbf{Spatial control and semantic steering on PIE-Bench.} Each group shows the source, unmasked DirectEdit, DirectEdit with the predicted mask, and DS-Edit from left to right. The last two columns share the same mask, illustrating the effect of steering on (a) object replacement, (b) accessory addition, (c) hairstyle changes, and (d) umbrella recoloring.}
\label{fig:qual}
\end{figure*}

\subsection{Local Steering and Target Anchoring}
Table~\ref{tab:abl} compares unmasked editing (A) and masked editing (B) with the full method (E) and variants without projection (C) or without the anchor (D). We estimate individual 95\% confidence intervals for paired differences by bootstrapping images (Appendix~A.4).

\lead{Steering under a fixed mask}
With the same predicted mask, DS-Edit improves edited-region CLIP over B on 435 images, with a mean gain of 0.330 and a confidence interval of $[0.208,0.450]$. Background LPIPS increases by 3.002. Relative to A, DS-Edit reduces background LPIPS by 46.352 on average, with improvements on 543 of the 556 images with background regions.

\begin{table}[t]
\caption{\textbf{Steering ablations.} $M$, $b$, $Q$, and $a$ denote the mask, local direction, protection basis, and target anchor. The lower panel reports paired mean differences in edited-region CLIP with 95\% confidence intervals.}
\label{tab:abl}
\centering\footnotesize\setlength{\tabcolsep}{3pt}\renewcommand{\arraystretch}{1.17}
\begin{tabularx}{\linewidth}{X|cccc|rrr}
\hline
\rowcolor{head}\textbf{ID}&$M$&$b$&$Q$&$a$&Struct.\dn&LPIPS\dn&Edit CLIP\up\\\hline
A&\no&\no&\no&\no&15.266&67.641&22.517\\
B&\yes&\no&\no&\no&4.579&18.286&21.880\\
C&\yes&\yes&\no&\yes&6.254&21.311&22.210\\
D&\yes&\yes&\yes&\no&5.511&19.830&22.051\\
\rowcolor{ours}\textbf{E}&\yes&\yes&\yes&\yes&6.221&21.288&22.210\\\hline
\multicolumn{8}{l}{Paired differences in edited-region CLIP}\\\hline
\multicolumn{5}{l|}{E $-$ B \quad Steering}&$+0.330$&\multicolumn{2}{r}{$[0.208,\,0.450]$}\\
\multicolumn{5}{l|}{E $-$ D \quad Anchor}&$+0.158$&\multicolumn{2}{r}{$[0.067,\,0.251]$}\\
\multicolumn{5}{l|}{E $-$ C \quad Projection}&$-0.001$&\multicolumn{2}{r}{$[-0.032,\,0.030]$}\\\hline
\end{tabularx}
\end{table}

\lead{Cross-context target anchor}
With the local direction and protection basis fixed, adding the anchor improves edited-region CLIP on 399 images. Relative to D, the full method raises edited-region and whole-image CLIP by 0.158 and 0.169, respectively, while background LPIPS increases by 1.458. The gains at both scales indicate that a direction shared across contexts complements the local shift estimated from a single image.

\subsection{Attribute Disentanglement in Feature Space}
Projection acts directly on feature updates. To quantify their overlap with protected attributes, we aggregate squared norms across injection steps, layers, and locations for each image. We define the fraction of energy removed by projection as
\begin{equation}
\rho=1-\frac{\sum_{t,\ell,i}\norm{y_{t,i}^{\ell}}^2}
{\sum_{t,\ell,i}\norm{d_{t,i}^{\ell}}^2}.
\end{equation}
By the orthogonal decomposition in \eqref{eq:project}, $\rho$ is the fraction of candidate update energy in the protection subspace. Measuring $y$ before norm recovery isolates the effect of projection.

\begin{table}[t]
\caption{\textbf{Update energy removed by projection (\%).} We group images by the number of protected directions. The overall column aggregates energy across layers per image before averaging across images.}
\label{tab:proj}
\centering\footnotesize\setlength{\tabcolsep}{3pt}\renewcommand{\arraystretch}{1.2}
\begin{tabularx}{\linewidth}{X|r|rrr|r}\hline
\rowcolor{head}\textbf{Basis}&Images&Layer 2&Layer 8&Layer 14&Overall\\\hline
Empty&135&0&0&0&0\\
Rank 1&248&5.38&3.92&2.66&2.94\\
Rank 2&317&11.67&7.66&5.51&6.06\\\hline
\rowcolor{ours}\textbf{Nonempty}&565&8.91&6.02&4.26&\cellcolor{hit}\textbf{4.69}\\\hline
\end{tabularx}
\end{table}

\lead{Layerwise changes}
For the 565 images with a nonempty basis, projection removes an average of 4.69\% of the candidate energy (Table~\ref{tab:proj}). The mean fractions decrease with depth from 8.91\% to 6.02\% and 4.26\%, indicating greater overlap with protected directions in earlier layers. The same depth trend holds within each rank group. For one protected direction, the fraction falls from 5.38\% to 2.66\% between the first and last injection layers. For two directions, it falls from 11.67\% to 5.51\%. In Fig.~\ref{fig:qual}(d), the model selects coat color and weather for protection. Together, these directions account for 15.19\% of the candidate energy.

\lead{Orthogonality after norm recovery}
Before writing updates back to half-precision features, we divide the energy of the recovered update in the protection subspace by the total energy before projection. The maximum ratio across images is below $1.8\times10^{-14}$, consistent with the orthogonality property of \eqref{eq:restore}.

\lead{Image-level effects}
With the same local direction and anchor, enabling projection (E versus C) changes background LPIPS by $-0.023$ and edited-region CLIP by $-0.001$ on average. The paired confidence intervals include zero for all seven image metrics.

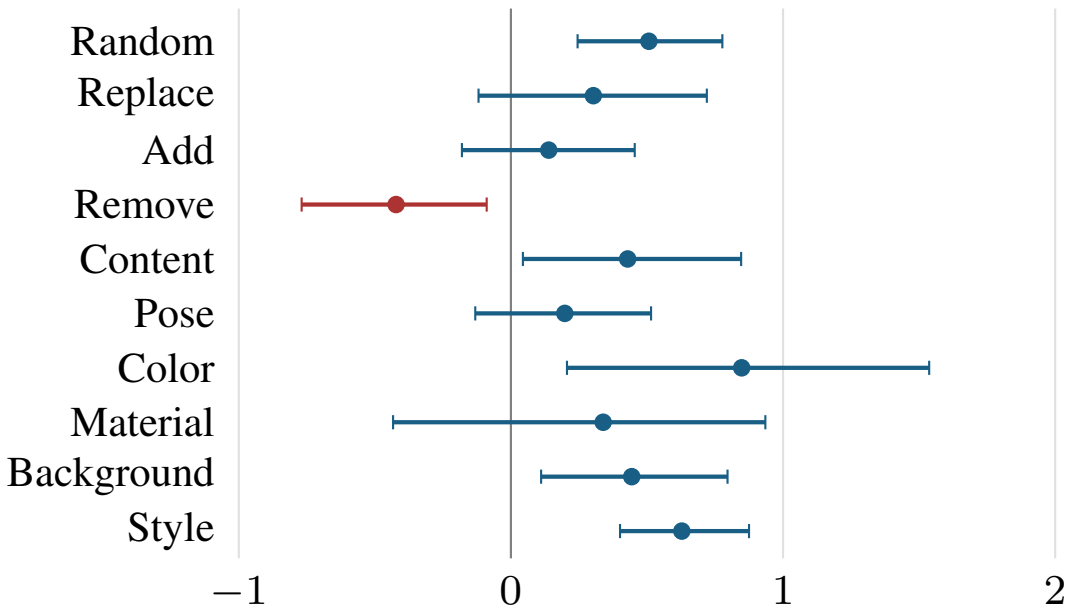
\begin{figure}[t]
\centering
\begin{tikzpicture}[x=1.8cm,y=.36cm,font=\footnotesize]
\foreach \x in {-1,0,1,2}{\draw[gray!24] (\x,.5)--(\x,10.6);\node[below] at (\x,.5){$\x$};}
\draw[gray,thin] (0,.5)--(0,10.6);
\foreach \y/\name/\avg/\lo/\hi in {
10/Random/.507/.245/.777,9/Replace/.303/-.119/.720,8/Add/.139/-.180/.455,7/Remove/-.422/-.769/-.089,6/Content/.429/.044/.846,5/Pose/.198/-.131/.515,4/Color/.848/.206/1.537,3/Material/.339/-.433/.935,2/Background/.444/.111/.796,1/Style/.628/.401/.875}{
\node[anchor=east] at (-1.02,\y){\name};
\pgfmathparse{\avg<0?1:0}\ifnum\pgfmathresult=1\def\cc{bad}\else\def\cc{deep}\fi
\draw[\cc,line width=.8pt] (\lo,\y)--(\hi,\y);
\draw[\cc] (\lo,\y-.13)--(\lo,\y+.13) (\hi,\y-.13)--(\hi,\y+.13);
\fill[\cc] (\avg,\y) circle (1.65pt);}
\end{tikzpicture}
\caption{\textbf{Steering by edit category.} Dots show mean differences in edited-region CLIP (E minus B). Bars indicate paired 95\% confidence intervals. Positive values favor steering.}
\label{fig:cat}
\end{figure}

\subsection{Edit Categories and Qualitative Results}
Figure~\ref{fig:cat} shows how steering changes edited-region CLIP under a fixed mask. Color and style edits gain 0.848 and 0.628 points on average. Both specify a target appearance that can be expressed across contexts. Object removal shows a mean decrease of 0.422.

In Fig.~\ref{fig:qual}(a), the cat remains outside the fishbowl after object replacement. In (c), the person continues to face away from the camera after a hairstyle change. Steering sharpens the outline of the new headband in (b). In (d), the umbrella and coat are initially pink. Most of the canopy turns yellow while the coat stays pink.

\lead{Excluding pilot images}
We exclude the 20 images used to select anchor strength and 100 images from an earlier cross-category study. On the remaining 580 images, DS-Edit improves edited-region CLIP over B by 0.242 on average, with a confidence interval of $[0.115,0.369]$. Background LPIPS increases by 2.930 on the 461 images with background regions.

\subsection{Do Alignment and Preservation Improve Together?}
Average scores leave open whether the same images benefit on both axes. We therefore compare the full method with each reference on the 556 images for which both metrics are defined. For each image, we record whether edited-region CLIP increases and whether background LPIPS decreases, using the unrounded scores for both decisions.

\begin{table}[t]
\caption{\textbf{Joint outcomes on 556 images.} Each column compares DS-Edit with one DirectEdit configuration. An alignment gain means higher edited-region CLIP. A preservation gain means lower background LPIPS.}
\label{tab:joint}
\centering\footnotesize\renewcommand{\arraystretch}{1.15}
\begin{tabularx}{\linewidth}{X|rr}
\hline
\rowcolor{head}\textbf{Outcome}&\textbf{No mask (A)}&\textbf{Mask (B)}\\\hline
\rowcolor{ours}Both improve&267&68\\
Only alignment improves&6&268\\
Only preservation improves&276&39\\
Neither improves&7&181\\\hline
\end{tabularx}
\end{table}

DS-Edit improves alignment over unmasked DirectEdit on 273 images (Table~\ref{tab:joint}). Of these, 267 also show better background preservation. Masking alone sets a stronger reference for preservation. Under this fixed mask, steering improves alignment on 336 images, including 68 for which background LPIPS also decreases. On the other 268, better alignment comes with greater background change.

Of the 336 images with higher edited-region CLIP than B, 328 also have lower background LPIPS than A. These images account for 59.0\% of the 556 evaluated cases.

\section{Conclusion}
DS-Edit extracts both edit locations and semantic directions from prompt-induced feature differences. A cross-context anchor reinforces the intended change, while a dynamic protection subspace filters out components aligned with other attributes. Adjusting the update magnitude along the projected direction preserves orthogonality. On PIE-Bench, DS-Edit leads the comparison on structural distance and three background metrics. Under a fixed spatial mask, steering also improves local alignment with the target prompt.

\bibliographystyle{IEEEtran}
\bibliography{references}
\clearpage
\onecolumn
\pagestyle{plain}
\setcounter{figure}{0}
\setcounter{table}{0}
\renewcommand{\theHfigure}{app.\arabic{figure}}
\renewcommand{\theHtable}{app.\arabic{table}}
\renewcommand{\thefigure}{S\arabic{figure}}
\renewcommand{\thetable}{S\arabic{table}}
\newcounter{suppsec}
\newcounter{supptopic}[suppsec]
\renewcommand{\thesuppsec}{\Alph{suppsec}}
\renewcommand{\thesupptopic}{\thesuppsec.\arabic{supptopic}}
\newcommand{\parttitle}[1]{\par\refstepcounter{suppsec}\pdfbookmark[1]{Appendix \thesuppsec. #1}{supp.\thesuppsec}{\Large\bfseries Appendix~\thesuppsec.\enspace #1\par}\medskip}
\newcommand{\topic}[1]{\par\smallskip\refstepcounter{supptopic}{\large\bfseries\thesupptopic\quad #1\par}\nobreak}
\newenvironment{tabblock}[1]{\par\begingroup\small\refstepcounter{table}\textbf{Table~\thetable.} #1\par\centering\setlength{\tabcolsep}{5pt}}{\par\endgroup}
\renewcommand{\arraystretch}{1.17}
\setlength{\parindent}{0pt}
\setlength{\parskip}{3pt}
\parttitle{Implementation Details}
\label{app:settings}
\topic{Inversion and localization}
We freeze SD3.5 Medium and use DirectEdit inversion and stepwise correction. Indices start at zero. We measure channelwise root mean square (RMS) differences at matched states and pool velocity responses onto the token grid. For each spatial map we map its 35th and 97.5th percentiles to zero and one, clipping the result to $[0,1]$. We rescale before and after averaging over time. We average the feature maps across layers, combine this average with the velocity map at equal weights, smooth locally and rescale to obtain $m$. We clip $(m-0.17)/0.21$ to $[0,1]$ and interpolate to image resolution to obtain the blending mask $M$.

\topic{Attributes and directions}
We exclude the target factor before verifying the other candidates. For each retained attribute, the generator compares the observed value with two alternatives. Each target anchor uses two source--target prompt pairs. Within a pair, both prompts share the same noise state. We average the signed shifts over pairs, positions and sampled steps before normalizing each layer's direction.

\topic{Feature injection}
The scale $s$ equals the RMS of hidden features in the third DirectEdit branch times the square root of the channel count. We update only the fourth branch. To avoid division by zero, we multiply the residual $y_i$ by $1+m_i(\norm{d_i}/\max(\norm{y_i},10^{-20})-1)$. A zero residual yields a zero update.

\topic{Paired statistics}
We bootstrap images with replacement 10,000 times using seed 2026. We use the 2.5th and 97.5th percentiles of the resampled means as pointwise confidence bounds. Each resample preserves method pairing within images.

\begin{tabblock}{\textbf{Default settings.} All categories share the same generation and steering parameters.}
\begin{tabularx}{\linewidth}{lX}
\toprule\rowcolor{head}\textbf{Stage}&\textbf{Configuration}\\\midrule
Generation & $512\times512$, 30 inversion and 30 editing steps, source/target guidance 1/2, seed 2024\\
Localization & Steps 5--24, layers 6, 12, 18, $32\times32$ grid, $3\times3$ mean filter\\
Verification & CLIP ViT-L/14, minimum margin 0.01, at most two protected directions\\
Direction estimation & Steps 0, 5, 10, 15, 20, 25, paired noise seed 712\\
\rowcolor{ours}Steering & Layers 2, 8, 14, $\alpha=0.65$, $\lambda=0.035$, $g(m_i)=\min(1,1.65m_i)$\\
\bottomrule\end{tabularx}\end{tabblock}

\medskip
\hrule\smallskip
\textbf{Algorithm 1}\quad DS-Edit at inference time\par
\hrule\smallskip
\textbf{Input}\enspace Source image $I$, prompts $c_{\rm src},c_{\rm tgt}$, attribute plan and anchor pairs.\\
\textbf{Output}\enspace Edited image $\hat I$.\par
\begin{tabularx}{\linewidth}{@{}rX@{}}
1 & Invert $I$ under $c_{\rm src}$ and retain the trajectory and stepwise corrections.\\
2 & Read both prompts at each shared state. Cache signed shifts and compute $m$ and $M$.\\
3 & Verify non-target attributes against $I$. Form a layerwise basis $Q_\ell$ and target anchor $a_\ell$.\\
4 & \textbf{For each} denoising step and selected layer, compute the region-weighted shift.\\
5 & \quad Combine local and regional shifts and add the spatially weighted target anchor.\\
6 & \quad Project the sum onto the orthogonal complement of $Q_\ell$ and recover its norm using $m$.\\
7 & \quad Add the resulting vector to the target features and continue the forward pass.\\
8 & Apply masked blending at each step and decode the final target latent.\\
\end{tabularx}
\hrule

\clearpage\parttitle{Attribute Discovery and Verification}
\topic{Binding a change to its referent}
An edit can target one instance of a property while leaving another instance of the same property intact. In Fig.~\ref{fig:umbrella}, pink describes both the umbrella and the jacket. The planner binds the change to the umbrella. This leaves jacket color eligible for protection even though its source value matches the color being replaced.

\par\begingroup\centering\includegraphics[width=.9\linewidth]{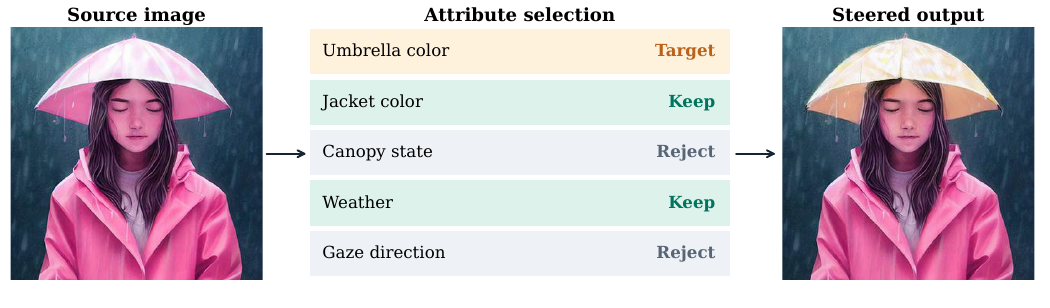}\par\refstepcounter{figure}\small\raggedright\textbf{Figure~\thefigure.} \textbf{From a shared color to distinct roles.} The umbrella changes from pink to yellow. We exclude umbrella color before scoring candidates. The source image supports the jacket color and rainy weather under both phrasings.\label{fig:umbrella}\par\endgroup

\topic{Prompt and selection rule}
The multimodal assistant identifies the requested change and its referent, then proposes four visible properties compatible with the edit. Each template contrasts the observed value with two alternatives. We pair these plans with independently cached target anchors. The code includes the fixed prompts, all 700 plans and the anchor pairs used for each image.

For every non-target candidate, we encode each value alone and in a short description of the scene. We average the two text embeddings, normalize the result and compare it to the source image embedding. The source value must rank first under both phrasings and their combination. We require a margin of at least 0.01 over the runner-up in the combined score and keep the two largest eligible margins per image.

\begin{tabblock}{\textbf{Verification trace for Fig.~\ref{fig:umbrella}.} The gap is the top score minus the runner-up. A large gap only qualifies a candidate when the source value wins consistently.}
\begin{tabularx}{\linewidth}{Xllll}
\toprule\rowcolor{head}Property & Source & Alternatives & Gap & Decision\\\midrule
Umbrella color & Pink & Yellow, blue & -- & Edit target\\
\rowcolor{ours}Jacket color & Pink & Black, yellow & 0.0489 & Retain\\
Canopy state & Open & Closed, partly folded & 0.0002 & Reject\\
\rowcolor{ours}Weather & Rainy & Snowy, sunny & 0.0252 & Retain\\
Gaze & Down & Up, to the side & 0.0054 & Reject\\
\bottomrule\end{tabularx}\end{tabblock}

\topic{Cross-context anchors}
The target anchor averages the feature shifts of two text pairs. In the umbrella example, each pair changes pink to yellow in a different context. Raincoats and handbags appear only in the anchor text. The input determines where the shared direction enters the update.

\begin{tabblock}{\textbf{Three cached plans.} Anchor contexts summarize the two prompt pairs. The last column lists the selected source properties.}
\begin{tabularx}{\linewidth}{lXX}
\toprule\rowcolor{head}Requested transformation & Anchor contexts & Protected source attributes\\\midrule
Recolor umbrella & Pink to yellow raincoat and handbag & Pink jacket, rainy weather\\
Add cygnets & Dog and horse, alone or with babies & White feathers, swimming\\
Give moon a golden finish & Silver to gold star and sphere & White stars, dark blue sky\\
\bottomrule\end{tabularx}\end{tabblock}

\topic{Coverage on PIE-Bench}
Of 2,800 candidates, 1,712 rank the observed value first under the combined score. Agreement across phrasings leaves 1,410, and the margin test retains 1,000. The per-image cap selects 882 directions. Of the 700 images, 248 receive one direction and 317 receive two. The other 135 use local steering and the target anchor with an identity projection.

\clearpage\parttitle{Semantic Steering and Attribute Disentanglement}
\topic{Tracking responses along the inversion trajectory}
Paired feature shifts locate the response to a prompt change. We average their channelwise RMS over layers and consecutive steps before velocity fusion.

\par\begingroup\centering\includegraphics[width=.80\linewidth]{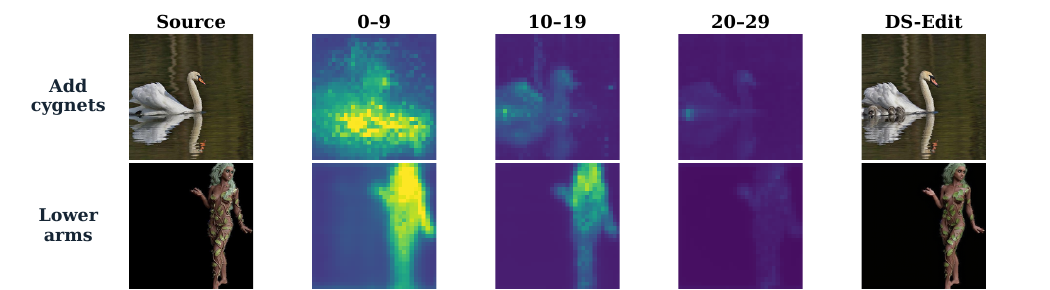}\par\refstepcounter{figure}\small\raggedright\textbf{Figure~\thefigure.} \textbf{Prompt responses along the trajectory.} Each map averages ten steps indexed in generation order. Maps in each row share a scale from zero to the pooled 99th percentile. The strongest early responses occur near the waterline and the raised arms.\par\endgroup

\topic{Separating the edit direction from protected attributes}
\par\begingroup\centering\includegraphics[width=.82\linewidth]{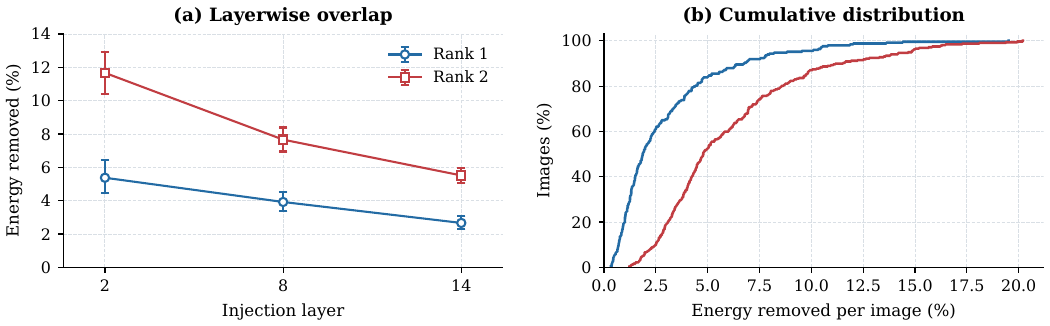}\par\refstepcounter{figure}\small\raggedright\textbf{Figure~\thefigure.} \textbf{Overlap with the protection subspace.} (a) Means and image-level bootstrap 95\% intervals for each injection layer. (b) Cumulative distributions of the fraction of energy removed, aggregated across layers within each image. Basis ranks correspond to different sets of images.\par\endgroup
Projection removes the part of the anchored update aligned with verified non-target attributes. Median energy removal is 1.87\% for rank-one bases and 4.79\% for rank-two bases. Overlap decreases in deeper layers in both groups.

\topic{Restoring edit strength while preserving orthogonality}
For an orthonormal basis $Q$, write $d=d_\parallel+y$ with $d_\parallel=(dQ)Q^\top$. For any feasible vector $v$ satisfying $vQ=0$, orthogonality gives $\|d-v\|_2^2=\|d_\parallel\|_2^2+\|y-v\|_2^2$. Thus $y$ uniquely minimizes displacement from $d$ before norm recovery.
\par\begingroup\centering\includegraphics[width=.81\linewidth]{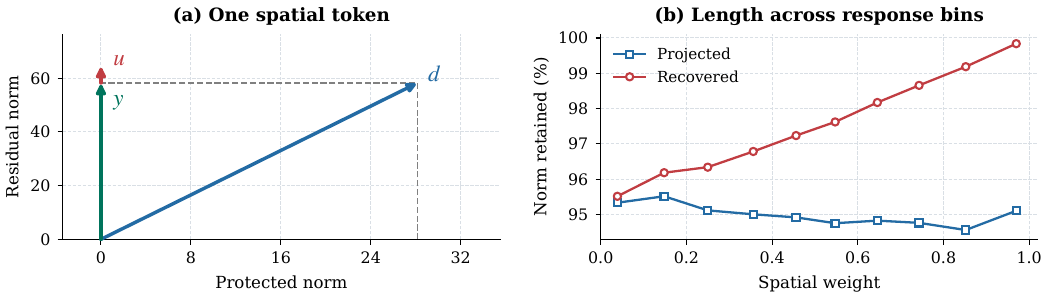}\par\refstepcounter{figure}\small\raggedright\textbf{Figure~\thefigure.} \textbf{Measured update geometry.} The axes give the lengths along the protected subspace and its orthogonal complement. For the swan, we show the token with the largest protected component (step 8, layer 14). Projection shortens the update from 64.64 to 58.19. At $m=0.978$, recovery restores the length to 64.50. Panel (b) averages the percentage of original length retained across nonzero updates in ten spatial weight bins for this image.\par\endgroup
Recovery scales the residual $y$ along its own direction, so the recovered update $u$ remains orthogonal to the protected attributes ($uQ=0$). For $y\ne0$, its length interpolates from $\|y\|_2$ to $\|d\|_2$ with spatial weight $m\in[0,1]$. A zero residual stays zero.

\clearpage\parttitle{Extended Ablations}
\topic{How anchoring and projection shape semantic steering}
We hold inversion and generation settings fixed. A and B isolate spatial masking. With the same mask, steering raises edited-region CLIP from 21.880 (B) to 22.210 (E). Adding the anchor to projected steering (D to E) accounts for 0.159 points. Projecting the anchored update (C to E) reduces structural distance from 6.254 to 6.221 at the same reported edit score. Background metrics cover 556 images and all other metrics cover 700.

\begin{tabblock}{\textbf{Complete component ablation.} Full and Edit denote whole-image and edited-region CLIP. Structural distance and LPIPS are scaled by $10^3$, MSE by $10^4$, and SSIM by $10^2$.}
\begin{tabularx}{\linewidth}{Xrrrrrrr}
\toprule\rowcolor{head}Configuration & Struct.$\downarrow$ & PSNR$\uparrow$ & LPIPS$\downarrow$ & MSE$\downarrow$ & SSIM$\uparrow$ & Full$\uparrow$ & Edit$\uparrow$\\\midrule
A. DirectEdit & 15.266 & 26.174 & 67.641 & 34.059 & 88.737 & 26.133 & 22.517\\
B. Mask only & 4.579 & 31.923 & 18.286 & 11.608 & 93.424 & 25.222 & 21.880\\
C. No projection & 6.254 & 31.182 & 21.311 & 13.604 & 93.184 & 25.622 & 22.210\\
D. No anchor & 5.511 & 31.472 & 19.830 & 12.653 & 93.286 & 25.482 & 22.051\\
\rowcolor{ours}\textbf{E. Full model} & 6.221 & 31.186 & 21.288 & 13.577 & 93.178 & 25.652 & 22.210\\
\bottomrule\end{tabularx}\end{tabblock}

\topic{Variation across instructions}
Under the same mask, steering improves mean edited-region CLIP in nine of ten categories, with the largest gains for color and style. Appendix~G examines object removal. Only two style edits leave a measurable background.

\begin{tabblock}{\textbf{DS-Edit by category.} $n_b$ counts images with background regions. $\Delta$ is the mean paired change in Edit CLIP from B to E. The random category is the benchmark's mixed set.}
\setlength{\tabcolsep}{3pt}
\begin{tabularx}{\linewidth}{Xrrrrrrrrrr}
\toprule\rowcolor{head}Category & $n$ & $n_b$ & Struct. & PSNR & LPIPS & MSE & SSIM & Full & Edit & $\Delta$\\\midrule
Random & 140 & 121 & 6.50 & 32.34 & 18.30 & 12.34 & 93.31 & 25.30 & 22.76 & +0.51\\
Replace & 80 & 80 & 9.57 & 30.05 & 26.42 & 15.08 & 92.44 & 25.33 & 20.78 & +0.30\\
Add & 80 & 53 & 5.41 & 30.40 & 25.27 & 16.12 & 93.92 & 26.88 & 24.34 & +0.14\\
Remove & 80 & 80 & 5.65 & 29.73 & 23.42 & 15.08 & 91.76 & 24.54 & 17.04 & -0.42\\
Content & 40 & 36 & 5.78 & 31.68 & 22.07 & 11.76 & 94.16 & 25.79 & 22.36 & +0.43\\
Pose & 40 & 35 & 5.86 & 30.95 & 21.29 & 13.62 & 91.56 & 27.04 & 22.35 & +0.20\\
Color & 40 & 39 & 7.06 & 29.52 & 26.71 & 17.41 & 91.64 & 26.47 & 21.10 & +0.85\\
Material & 40 & 40 & 7.32 & 34.16 & 16.35 & 8.73 & 95.21 & 26.63 & 24.19 & +0.34\\
Background & 80 & 70 & 5.18 & 31.86 & 14.68 & 11.89 & 94.83 & 25.05 & 21.96 & +0.44\\
Style & 80 & 2 & 4.24 & 30.15 & 15.74 & 13.86 & 93.91 & 25.42 & 25.38 & +0.63\\
\midrule\rowcolor{ours}All &700&556&6.22&31.19&21.29&13.58&93.18&25.65&22.21&+0.33\\
\bottomrule\end{tabularx}\end{tabblock}

\topic{Non-target attribute retention under a second encoder}
We evaluate the 882 attributes selected by ViT-L/14 with CLIP ViT-B/16. Using identical scene descriptions for the source and both outputs, we measure the full-image cosine similarity to the source value minus the best alternative, scaled by 100. Positive margins count as hits. We average first within each image and then over the 565 images with a nonempty basis.

\begin{tabblock}{\textbf{Source-value preference under ViT-B/16.} Hit rates give equal weight to each image. The count column gives equal weight to each attribute.}
\begin{tabularx}{\linewidth}{Xrrr}
\toprule\rowcolor{head}Image & Hits out of 882 & Image-averaged hit rate & Mean margin\\\midrule
Source & 774 & 87.61\% & 1.3356\\
C. Without projection & 752 & 84.87\% & 1.2579\\
\rowcolor{ours}E. With projection & 753 & 84.87\% & 1.2572\\
\bottomrule\end{tabularx}\par{\footnotesize Paired margin change (E minus C): $-0.0008$ (95\% CI $[-0.0096,0.0081]$).}\end{tabblock}

At a fixed target anchor, projection changes the source-value hit status for 13 attributes (seven gains and six losses). The image-averaged hit rate is 84.87\% in both settings. Appendix~C traces the corresponding intervention in feature space.

\clearpage\topic{Controlled sensitivity study}
We draw two images per category from the 580 non-pilot images, requiring at least one verified attribute. We sort the original category names and image identifiers, then sample without replacement with a Python random seed of 2026. This gives a balanced diagnostic set of 20 images, including 17 with measurable backgrounds. All runs share the same image, prompts, inversion, predicted mask and anchor texts.

\topic{Anchor strength}
We vary anchor strength $\lambda$ with the same image-specific protection basis. Configuration D supplies the zero-strength reference. The default run reproduces all 20 images and their seven metrics.
\par\begingroup\centering\includegraphics[width=1\linewidth]{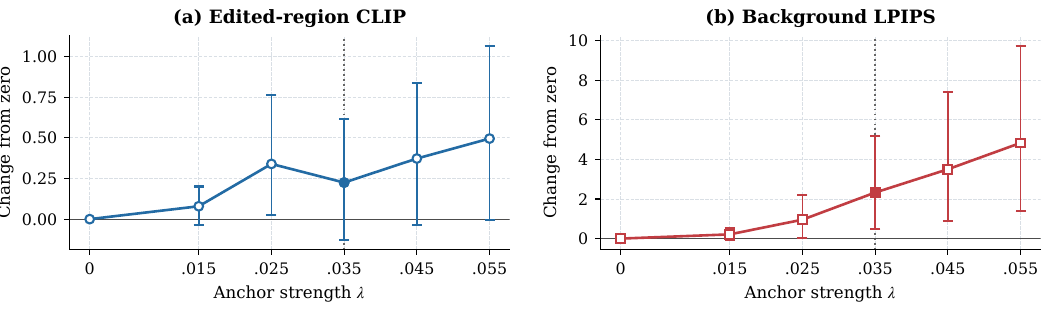}\par\refstepcounter{figure}\small\raggedright\textbf{Figure~\thefigure.} \textbf{Sensitivity to the target anchor.} Lines connect mean changes. Vertical bars are 95\% bootstrap intervals for changes relative to zero strength. The vertical guide marks the main setting.\par\endgroup
The anchor raises mean edited-region CLIP by 0.225 at the default strength of 0.035. Alignment varies nonmonotonically, with the strongest anchor producing both the highest mean score and the largest background LPIPS increase.
\topic{Protecting attributes and restoring magnitude}
The fixed alternative uses nine contrasts spanning surface, shape and scene, expressed on a vase and a chair. It projects the combined update at the same injection layers as the full method. In the layer comparison we move the intervention and recompute its basis at layers 6, 12 and 18. Turning off recovery keeps the projected vector at its original residual length.
\begin{tabblock}{\textbf{Matched sensitivity results.} The lower rows change one design choice at $\lambda=0.035$. Full and Edit are CLIP scores.}
\begin{tabularx}{\linewidth}{Xrrrrrrr}
\toprule\rowcolor{head}Setting & Struct.$\downarrow$ & PSNR$\uparrow$ & LPIPS$\downarrow$ & MSE$\downarrow$ & SSIM$\uparrow$ & Full$\uparrow$ & Edit$\uparrow$\\\midrule
$\lambda=0$ & 7.021 & 30.065 & 19.186 & 12.265 & 91.551 & 25.164 & 21.358\\
$\lambda=0.015$ & 7.362 & 30.062 & 19.400 & 12.261 & 91.522 & 25.225 & 21.437\\
$\lambda=0.025$ & 8.076 & 29.948 & 20.142 & 12.547 & 91.439 & 25.597 & 21.698\\
\rowcolor{ours}\textbf{Full} ($0.035$) & 7.661 & 29.729 & 21.511 & 13.221 & 91.270 & 25.679 & 21.583\\
$\lambda=0.045$ & 8.215 & 29.559 & 22.687 & 13.844 & 91.033 & 25.772 & 21.731\\
$\lambda=0.055$ & 8.870 & 29.367 & 24.017 & 14.591 & 90.846 & 25.992 & 21.854\\
\midrule No norm recovery & 8.063 & 29.748 & 21.358 & 13.149 & 91.327 & 25.654 & 21.641\\
Fixed basis & 8.127 & 29.691 & 21.685 & 13.446 & 91.275 & 25.454 & 21.566\\
Layers 6, 12, 18 & 7.862 & 29.523 & 22.048 & 14.185 & 91.336 & 25.727 & 21.658\\
\bottomrule\end{tabularx}
\par{\footnotesize\raggedright Full model minus each alternative, Edit CLIP (95\% CI). Zero strength: $+0.225$ $[-0.128,0.618]$. No recovery: $-0.058$ $[-0.141,0.011]$. Fixed basis: $+0.017$ $[-0.250,0.306]$.\par}\end{tabblock}
Norm recovery reduces mean structural distance by 0.402. Adapting the basis to each image lowers mean structural distance from 8.127 to 7.661 and background LPIPS from 21.685 to 21.511. Moving steering to layers 6, 12 and 18 increases background LPIPS by 0.536.
\topic{Anchor coverage in a separate pilot}
An earlier 20-image development study compared no anchor, a color-specific rule and a general anchor. Both anchor variants used $\lambda=0.055$ and shared the pilot's protection basis. The rule triggered on five images, while the general anchor covered all 20. Mean edited-region CLIP was 23.88, 24.34 and 24.88, respectively. Background LPIPS on the 15 eligible images was 15.76, 17.23 and 18.73. This pilot motivated using prompt pairs that also express changes in shape, material and object identity.

\clearpage\parttitle{Additional Qualitative Results}
\par\begingroup\centering\includegraphics[width=.908\linewidth]{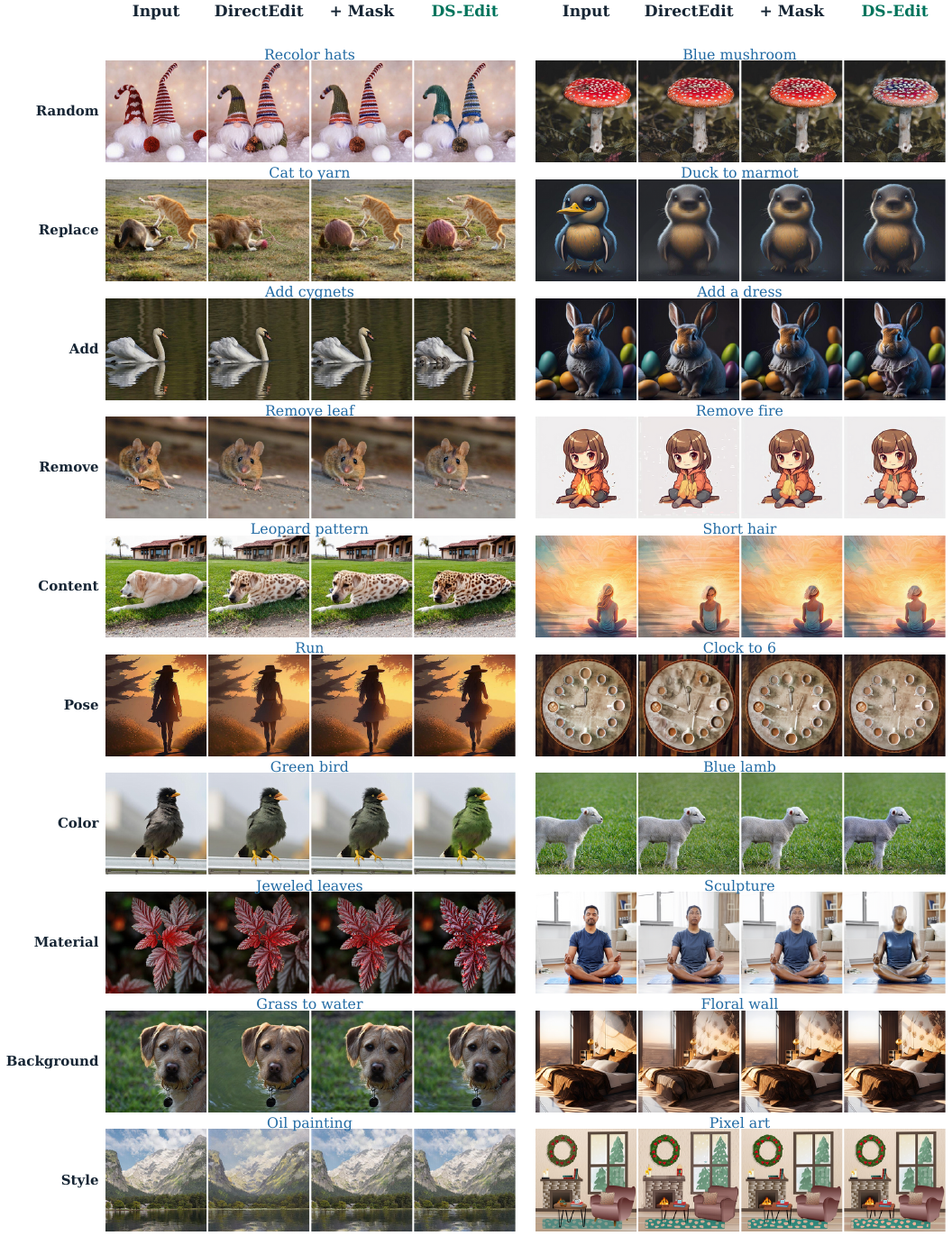}\par\refstepcounter{figure}\small\raggedright\textbf{Figure~\thefigure.} \textbf{Semantic steering across edit categories.} Each quartet shows the input, unmasked DirectEdit, DirectEdit with the predicted mask and DS-Edit. Blue labels summarize the requested change. The last two columns share a mask, isolating the effect of steering within the same spatial support.\par\endgroup

\clearpage\topic{Target and context details}
We compare the same image coordinates before and after editing. The orange boxes cover the intended change. The blue boxes identify a nearby detail whose appearance helps distinguish a localized edit from a broader change.
\par\begingroup\centering\includegraphics[width=.90\linewidth]{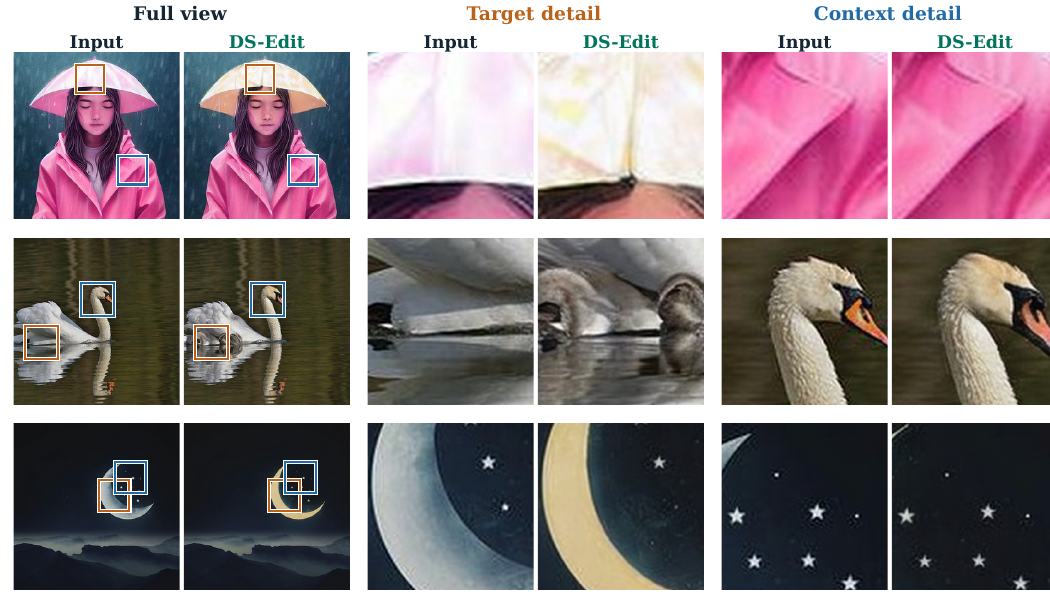}\par\refstepcounter{figure}\small\raggedright\textbf{Figure~\thefigure.} \textbf{Detail comparisons at matched coordinates.} The canopy changes color while the jacket remains pink. Cygnets appear near the adult swan, whose head remains visible in profile. The crescent becomes warmer while the stars stay white. Each crop pair uses the same scale.\par\endgroup

\topic{Component comparisons}
\par\begingroup\centering\includegraphics[width=.90\linewidth]{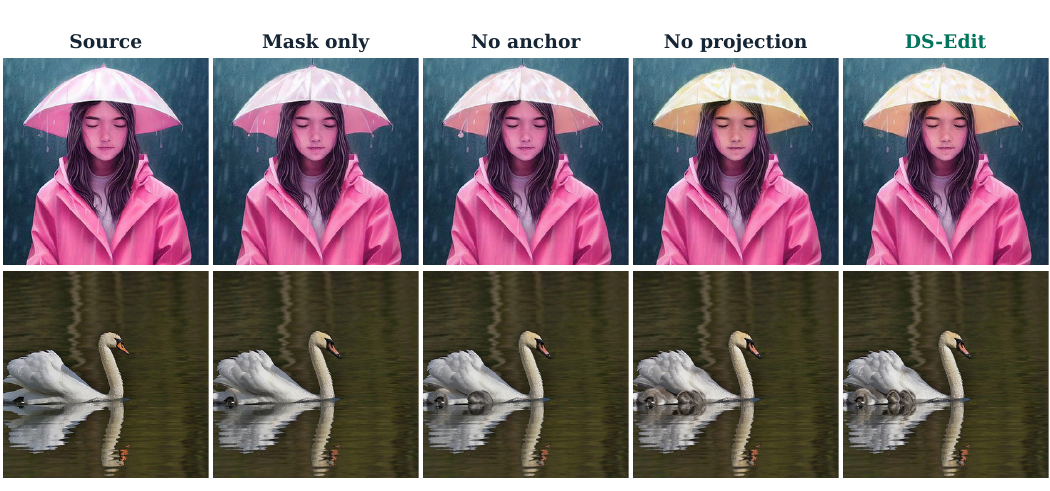}\par\refstepcounter{figure}\small\raggedright\textbf{Figure~\thefigure.} \textbf{Removing individual components.} From left to right, the columns show the input and configurations B, D, C and E. The four outputs share the same spatial mask.\par\endgroup

The anchor reinforces the intended change across different contexts. With local steering and projection alone, much of the canopy remains pink. Both anchored outputs introduce yellow while the jacket stays pink. For the swan, the anchor encodes a change from a lone adult to an adult with young. Steering introduces cygnets beside the adult, with their size and placement varying across configurations.

\clearpage\parttitle{Computational Efficiency}
\topic{Stage timing on an A100}
We compare 433 images with complete timings on a single NVIDIA A100 80~GB per process. Each editing pass runs from the end of attention-controller registration to image return and includes any steering operations. We time inversion, spatial readout and basis construction separately.

\begin{tabblock}{\textbf{Recorded stage times in seconds per image.} The first three rows are alternative editing passes. The following rows describe the preparation of DS-Edit.}
\begin{tabularx}{\linewidth}{Xrrr}
\toprule\rowcolor{head}Stage & 25th percentile & Median & 75th percentile\\\midrule
DirectEdit, unmasked pass &3.26&3.27&3.28\\
DirectEdit, masked pass &3.26&3.27&3.28\\
\rowcolor{ours}DS-Edit, steered pass &3.12&3.19&3.72\\\midrule
Source inversion &1.70&1.74&2.02\\
Spatial readout and auxiliary setup &3.17&3.30&3.63\\
Dynamic basis construction &0.41&0.48&0.83\\
\bottomrule\end{tabularx}\end{tabblock}

\topic{What determines the overhead?}
The median steered pass takes 3.19~s, compared with 3.27~s for each DirectEdit pass. Spatial readout and auxiliary setup account for the largest measured preparation cost. Each verified attribute adds one batch of two prompt pairs. Across all 700 images, median basis construction takes less than 1~ms for an empty basis, 0.42~s for rank one and 0.84~s for rank two.

Timings use cached plans and exclude model loading, prompt encoding, planning, verification, target-anchor extraction and evaluation. Peak PyTorch reservation per generation process was 13.42~GB (decimal), including initialization and all batches.

\parttitle{Limitations and Failure Cases}
\par\begingroup\centering\includegraphics[width=1\linewidth]{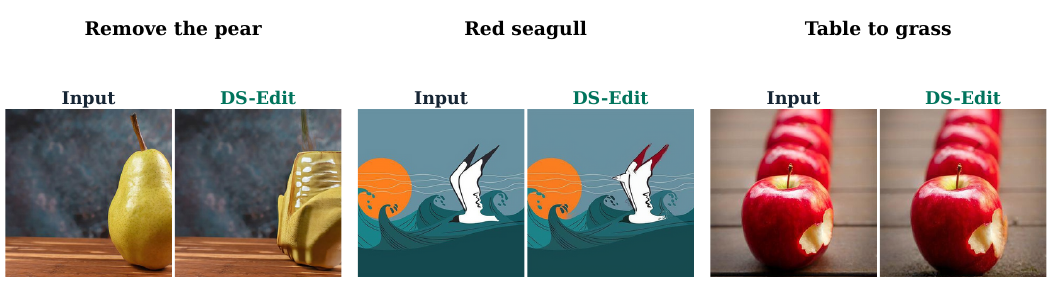}\par\refstepcounter{figure}\small\raggedright\textbf{Figure~\thefigure.} \textbf{Incomplete and spatially uneven edits.} Each pair shows the input and the full method. The labels state the requested changes.\par\endgroup

\textbf{Removal.} Removing the pear requires reconstructing the occluded table. The edited image retains the silhouette and introduces repeated edges. On the 80 removal instructions, steering lowers edited-region CLIP by 0.42 points relative to the mask-only configuration.

\textbf{Partial recoloring.} The seagull acquires red accents at the wing tips while much of the body stays white. A local response can concentrate on a discriminative part without covering the entire object.

\textbf{Background replacement.} The request to replace the table with grass leaves much of the original surface visible. This example illustrates the difficulty of changing an extended region around a foreground object whose appearance should remain stable.

\end{document}